\documentclass[letterpaper, 10 pt, conference]{ieeeconf}

\IEEEoverridecommandlockouts   % needed to use \thanks
\newif\ifanonymous
\anonymousfalse

\usepackage{times}
\usepackage{microtype}
\usepackage[T1]{fontenc}
\usepackage[utf8]{inputenc}

\usepackage{amsmath}
\usepackage{amssymb}

\usepackage{graphicx}
\usepackage{float}
\usepackage{wrapfig}       % text-wrapped figures (see figures/gate_vs_human.tex)
\usepackage{placeins}
\usepackage{stfloats}       % allows figure*/table* at the bottom of a page

\usepackage[font=small,labelfont=bf,labelsep=period,justification=justified]{caption}
\usepackage{subcaption}

\usepackage{booktabs}
\usepackage{multirow}
\usepackage{multicol}
\usepackage{array}
\providecommand{\hypthead}[1]{\begin{tabular}{@{}c@{}}#1\end{tabular}}
\providecommand{\pcell}[3]{\cellcolor[HTML]{#1}#2\,{\tiny$\pm$#3}}
\providecommand{\pcelld}[3]{\cellcolor[HTML]{#1}\textcolor{white}{#2\,{\tiny$\pm$#3}}}

\usepackage[dvipsnames]{xcolor}
\usepackage{colortbl}

\usepackage[dvipsnames]{xcolor}
\usepackage{pifont}

\usepackage{xspace}
\usepackage{url}
\usepackage{balance} % balance columns on the final page      
\definecolor{good}{RGB}{0,120,0}
\definecolor{bad}{RGB}{160,0,0}

\newcommand{\methodname}{RoboCommons\xspace}

\newif\ifnotes
\ifanonymous \notesfalse \else \notestrue \fi
\ifnotes
  \newcommand{\authnote}[3]{\textcolor{#2}{[#1: #3]}}
\else
  \newcommand{\authnote}[3]{}
\fi

\makeatletter
\let\NAT@parse\undefined
\makeatother
\usepackage[colorlinks,breaklinks,allcolors=black,bookmarks=false]{hyperref}
\ifanonymous
  \hypersetup{pdfauthor={},pdfsubject={},pdfkeywords={},pdfcreator={},pdfproducer={},
              pdftitle={RoboCommons: Open, Evolving Evaluation for Generalist Robot Policies}}
\fi

\title{\LARGE \bf
\methodname: Open, Evolving Evaluation for Generalist Robot Policies
}

\ifanonymous
  \author{Anonymous Author(s)%
  \thanks{Affiliations and acknowledgments omitted for blind review.} \vspace{-2em}
  }
\else
  \hypersetup{pdftitle={RoboCommons: Open, Evolving Evaluation for Generalist Robot Policies},
              pdfauthor={Yi Ru Wang, Carter Ung, Evan Gubarev, Christopher Tan, Max Argus,
                         Florian Shkurti, Homanga Bharadhwaj, Siddhartha Srinivasa, Dieter Fox}}
  \author{Yi Ru Wang$^{1,2\dagger}$, Carter Ung$^{1,2,3\dagger}$, Evan Gubarev$^{1,2}$,
  Christopher Tan$^{1}$, Max Argus$^{2}$,\\
  Florian Shkurti$^{2,4}$, Homanga Bharadhwaj$^{3}$, Siddhartha Srinivasa$^{*1}$,
  Dieter Fox$^{*1,2}$% <-this % stops a space
  \thanks{$^{\dagger}$Equal contribution. $^{*}$Equal advising.}%
  \thanks{$^{1}$University of Washington, Seattle, WA, USA
          {\tt\small yiruwang@cs.washington.edu}}%
  \thanks{$^{2}$Allen Institute for AI, Seattle, WA, USA}%
  \thanks{$^{3}$Johns Hopkins University, Baltimore, MD, USA}%
  \thanks{$^{4}$University of Toronto, Toronto, ON, Canada}%
  }
\fi

\begin{document}
%% Activates the @IEEEtranBSTCTL entry in references.bib (author lists ->
%% 3 names + et al. beyond 6).  Cites it into the .aux without printing it.
\bstctlcite{IEEEexample:BSTcontrol}
\IEEEaftertitletext{%
    \noindent\begin{minipage}{\textwidth}
        \centering
        \includegraphics[width=0.95\linewidth]{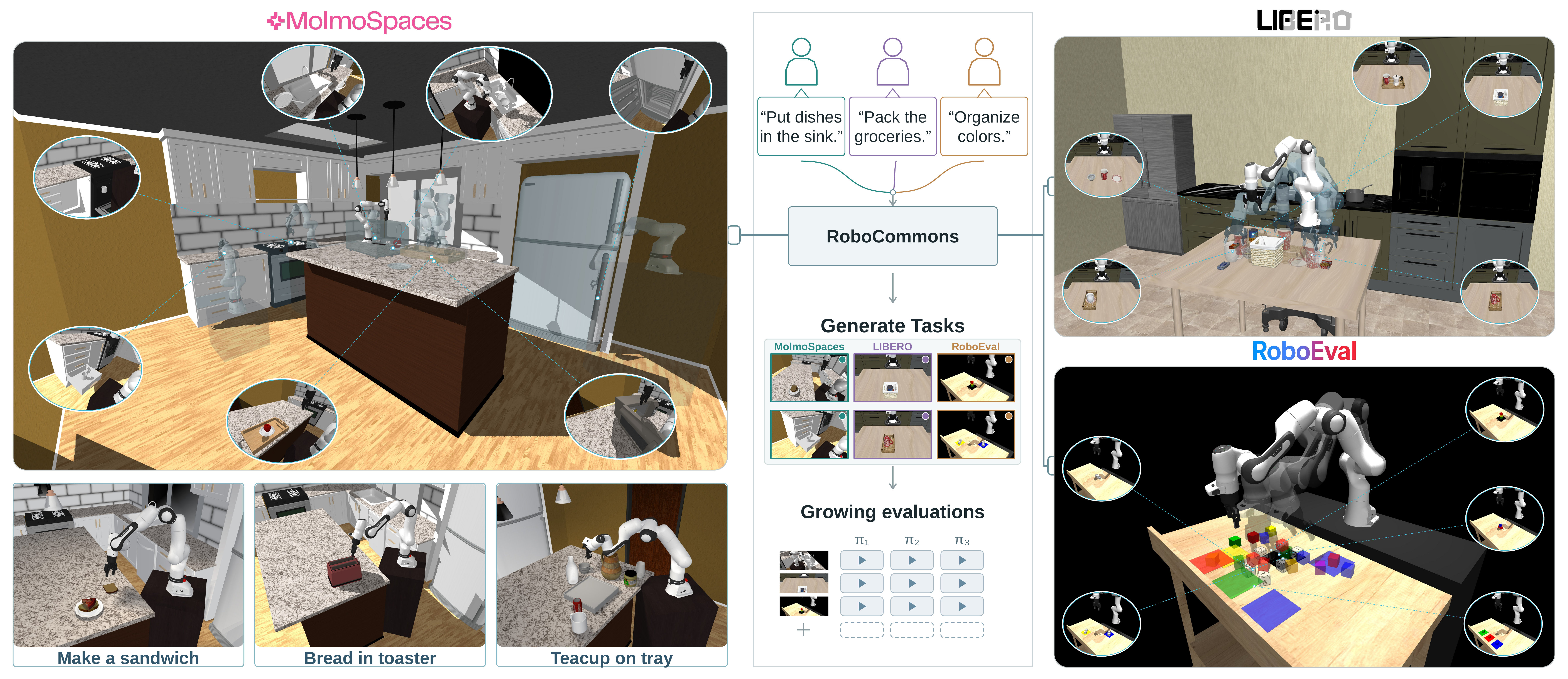}
        \captionof{figure}{%
    \textbf{Open-ended evaluation that grows alongside policy capabilities.} \methodname\ translates natural-language descriptions of behaviors users wish to evaluate (\emph{center}) into executable tasks within existing manipulation frameworks: MolmoSpaces~\cite{kim2026molmospaces} (\emph{left}), LIBERO~\cite{liu2023liberobenchmarkingknowledgetransfer} (\emph{top right}), and RoboEval~\cite{wang2025roboevalroboticmanipulationmeets} (\emph{bottom right}). Callouts show generated tasks, with three named examples below MolmoSpaces. User contributions accumulate in a shared, searchable repository, enabling policies $\pi_i$ to be evaluated on targeted task subsets that probe particular capabilities and failure modes. Evaluation can thus expand beyond the behaviors anticipated at benchmark design time.
}
        \label{fig:roboplayground_overview}
    \end{minipage}\endgraf
    \vspace{\baselineskip}
}
\maketitle
\thispagestyle{empty}
\pagestyle{empty}

%%%%%%%%%%%%%%%%%%%%%%%%%%%%%%%%%%%%%%%%%%%%%%%%%%%%%%%%%%%%%%%%%%%%%%%%%%%%%%%%
\begin{abstract}
\looseness=-1 
Generalist robotic manipulation policies are expanding in capability, yet their evaluation remains largely confined to tasks anticipated at benchmark design time. We introduce \textbf{\methodname}, a language-driven, multi-framework harness for \emph{open-ended evaluation} that enables users to specify behaviors they wish to evaluate and translates these requests into verified, executable tasks within existing manipulation frameworks. Generated tasks accumulate in a shared, searchable repository, enabling researchers to construct targeted evaluations and continually expand evaluation coverage. Across three manipulation frameworks and more than 300 generated tasks, we show that repository growth increases measured task diversity across language, visual observations, and motion. Our automated verifier achieves 98.5\% correctness among accepted tasks under human adjudication while retaining 93.6\% of valid tasks. A 26-participant user study demonstrates significantly higher usability and lower perceived workload compared to GenSim and Cursor. Evaluating eight policies across 15 policy--framework combinations and 35{,}000 episodes, we show that targeted task families and linked variations reveal capability gaps obscured by aggregate success rates, while difficulty-calibrated ratings improve policy comparisons under incomplete evaluation coverage. Together, these results establish a foundation for robotic evaluation as an extensible, cumulative process that evolves alongside the capabilities it seeks to measure.
\\ Webpage: \url{https://robo-commons.github.io}
\end{abstract}

%%%%%%%%%%%%%%%%%%%%%%%%%%%%%%%%%%%%%%%%%%%%%%%%%%%%%%%%%%%%%%%%%%%%%%%%%%%%%%%%

\section{Introduction}

Robot learning is rapidly shifting from specialized policies designed for narrowly defined tasks toward increasingly generalist models capable of following diverse instructions, manipulating many objects, and operating across a growing range of environments. As the capabilities of these policies expand, however, the way we evaluate them has remained comparatively static. Today's robotic manipulation benchmarks typically consist of fixed collections of expert-designed tasks that probe a predetermined set of behaviors~\cite{james2019rlbenchrobotlearningbenchmark, liu2023liberobenchmarkingknowledgetransfer, nasiriany2024robocasalargescalesimulationeveryday, mu2021maniskillgeneralizablemanipulationskill, pumacay2024colosseumbenchmarkevaluatinggeneralization, wang2025roboevalroboticmanipulationmeets}. These benchmarks have been critical for measuring progress, but a finite task suite can only test the capabilities and failure modes anticipated by its designers.
As policies become more capable, the space of relevant behaviors grows along many dimensions, including object types, spatial configurations, semantic instructions, physical interactions, and compositions of skills.
A model may therefore improve substantially or fail in important and unexpected ways, without either change being reflected by a fixed set of evaluation scenarios.
This creates a growing mismatch: \emph{while policy capabilities can evolve continuously, the evaluations used to characterize them are largely fixed at benchmark design time}.

Other areas of machine learning have responded to similar challenges by making evaluation more dynamic. Dynabench~\cite{kiela2021dynabenchrethinkingbenchmarkingnlp} continually introduces human-authored examples that expose weaknesses of contemporary models, LiveBench~\cite{white2025livebench} periodically refreshes its evaluation set as models improve, and Procgen~\cite{cobbe2020leveraging} evaluates agents over procedurally generated environment distributions rather than a small number of fixed instances. These efforts share a common principle: \emph{evaluation should be able to evolve alongside the systems it measures}. We seek to bring this principle to robotic manipulation through \emph{open-ended evaluation}, where new task semantics and scenarios can be continually authored rather than fully enumerated at benchmark design time.

Unlike a language benchmark, a manipulation task must be executable: assets and initial states must be configured, physical interactions must remain stable, success conditions must be implemented, and the resulting environment must interface correctly with the policy. Moreover, these abstractions differ across manipulation frameworks, each with its own task APIs, assets, simulator conventions, and evaluation protocols. Consequently, turning a newly observed capability or failure mode into a reproducible test often requires substantial expertise in the underlying simulation stack. Recent systems such as GenSim~\cite{wang2023gensim} and RoboGen~\cite{wang2024robogenunleashinginfinitedata} demonstrate that foundation models can automate parts of robotic task construction, primarily to expand training tasks and supervision. We instead ask a complementary question: \emph{can generative task construction make evaluation itself continuously extensible}? Doing so requires treating generated tasks not merely as transient sources of training experience but as reproducible evaluation artifacts that can be executed across policies, accumulated over time, and selectively reused to interrogate particular capabilities.

To this end, we introduce \textbf{\methodname}, a language-driven task orchestration harness for open-ended evaluation of robotic manipulation policies.
As shown in Fig.~\ref{fig:roboplayground_overview}, \methodname allows users to express behaviors they wish to evaluate through natural language and orchestrates their realization as executable evaluation tasks within existing manipulation frameworks.
Rather than replacing the rich simulation infrastructure already developed by the community, \methodname builds on top of it, providing a common authoring workflow while delegating execution to framework-specific backends.
This design allows \methodname to operate across heterogeneous evaluation ecosystems and to incorporate additional frameworks as the robotics landscape evolves.
Crucially, generated tasks do not disappear after a single evaluation.
\methodname accumulates them into a growing task repository, where evaluations can be searched and retrieved using natural-language descriptions and keywords.
Users can therefore construct targeted subsets of tasks corresponding to behaviors of interest, execute policies on those subsets, and expose capability-specific strengths and weaknesses.
Evaluation becomes not only a mechanism for producing an aggregate score but also a tool for actively \emph{interrogating} policy behavior.

An evolving task repository also introduces a measurement challenge.
As new tasks are contributed, exhaustively evaluating every policy on the entire repository becomes increasingly impractical, while success rates computed over different task subsets conflate policy capability with task difficulty.
\methodname therefore incorporates difficulty-calibrated ratings that enable comparisons under incomplete evaluation coverage and support adaptive selection of informative tasks, complementing targeted evaluations of specific policy capabilities.

We apply \methodname across three robotic manipulation frameworks and use it to generate a repository of more than 300 executable evaluation tasks.
We study how the resulting task space evolves as additional tasks are introduced and find that increasing the size of the repository continues to expand the diversity of behaviors represented in the evaluation rather than simply producing additional instances of a small set of existing scenarios.
Finally, we evaluate eight manipulation policies across three frameworks.
The resulting evaluations reveal substantial differences in policy behavior across tasks and targeted task subsets, exposing capability gaps that can be obscured when performance is summarized only through conventional aggregate benchmark scores.
Together, these results demonstrate how lowering the cost of task construction can transform evaluation from a fixed suite that policies repeatedly optimize against into an evolving process that grows alongside the capabilities it is intended to measure.

Our contributions are threefold:
\begin{itemize}
    \item \textbf{Open-ended evaluation orchestration.} We introduce \methodname, a language-driven harness that separates evaluation intent from framework-specific task implementation and validate it across three manipulation frameworks.
    \item \textbf{A growing evaluation repository.} We generate 300+ executable manipulation tasks and show that increasing repository scale continues to expand evaluation diversity.
    \item \textbf{Capability-oriented and difficulty-calibrated evaluation.} We evaluate eight manipulation policies across three frameworks, demonstrating how targeted task subsets expose capability gaps obscured by aggregate scores and how difficulty calibration enables more efficient comparisons across heterogeneous task subsets.
\end{itemize}
\section{Related Work}
\begin{figure*}[t]
    \centering
    \includegraphics[width=\textwidth]{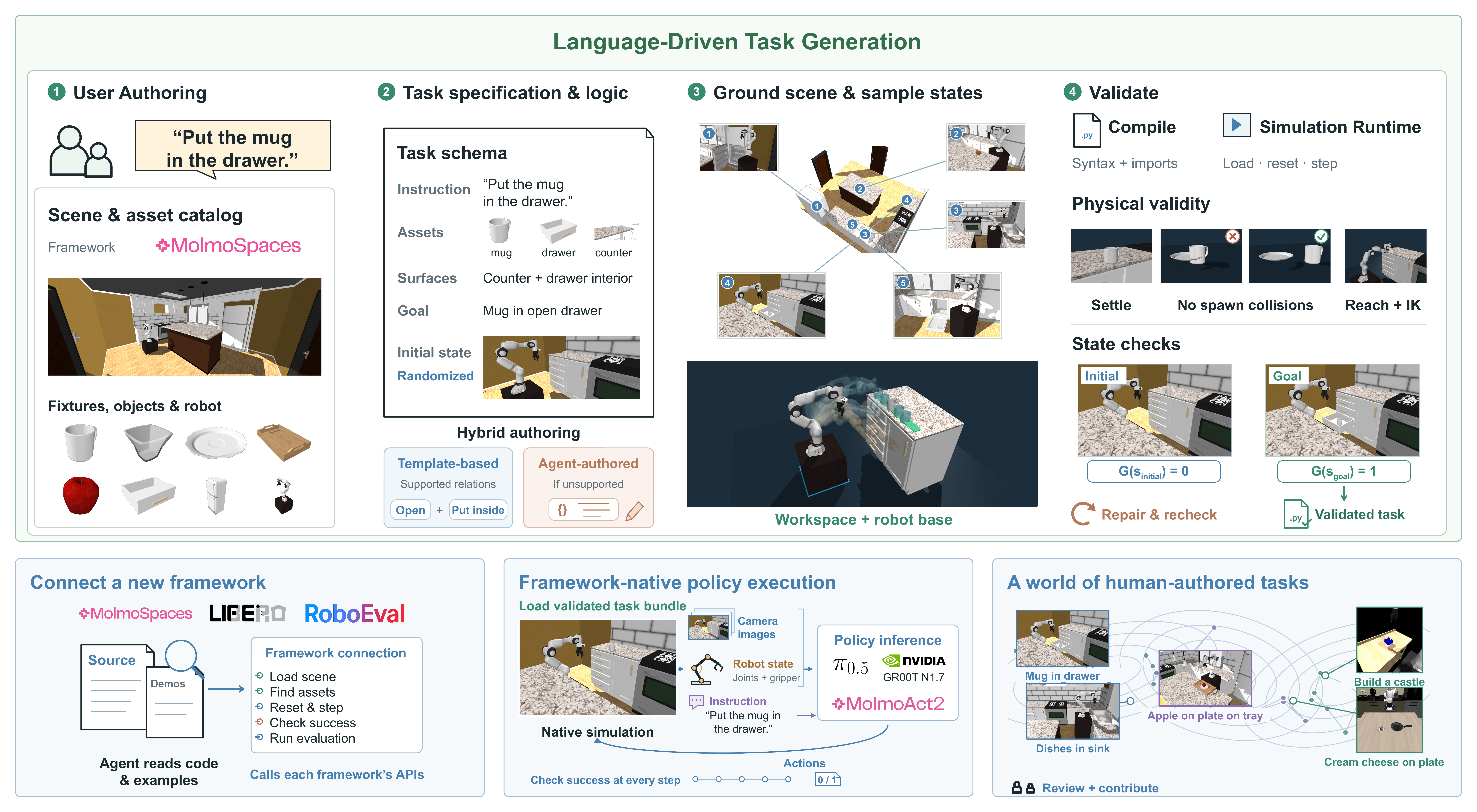}
    \vspace{-1em}
    \caption{
\textbf{System overview.}
The system converts a natural-language behavior description into a validated, framework-native evaluation task.
(\emph{Top}) A user specifies a behavior and selects a framework, scene, and assets. A VLM agent defines the instruction, relevant assets and surfaces, goal condition, and randomized initial state, using templates for supported relations and authoring new logic when needed. It then grounds the task in the scene, samples states within the robot's workspace, and validates compilation, simulator execution, stable and collision-free placement, inverse-kinematics reachability, and the goal condition, requiring \(G(s_{\mathrm{initial}})=0\) and \(G(s_{\mathrm{goal}})=1\). Failed checks trigger repair and revalidation.
(\emph{Bottom left}) To connect a new framework, the agent reads its code and examples and exposes native operations for scene loading, asset discovery, simulation, success checking, and evaluation.
(\emph{Bottom center}) Validated task bundles run in the framework's native simulator, which provides observations and instructions to the evaluated policy, executes its actions, and checks success at each step.
(\emph{Bottom right}) User requests accumulate into a growing bank of validated, human-specified tasks that can be reviewed, run, extended, and shared.
}

    \label{fig:system_overview}
\end{figure*}
\subsection{Evaluation and Benchmarking for Robotic Manipulation}

\looseness=-1
Robotic manipulation systems are most commonly evaluated using fixed benchmark suites composed of predefined task instances, environments, and success criteria, such as RLBench \cite{james2019rlbenchrobotlearningbenchmark}, LIBERO \cite{liu2023liberobenchmarkingknowledgetransfer}, RoboCasa \cite{nasiriany2024robocasalargescalesimulationeveryday}, Behaviour-1k \cite{li2024behavior1khumancenteredembodiedai}, ManiSkill \cite{mu2021maniskillgeneralizablemanipulationskill}, Colosseum \cite{pumacay2024colosseumbenchmarkevaluatinggeneralization},  Simpler \cite{li2024evaluatingrealworldrobotmanipulation}, and RoboEval \cite{wang2025roboevalroboticmanipulationmeets}. While these benchmarks have been instrumental in standardizing evaluation, they define evaluation over a fixed and finite set of expert-authored tasks, with task structure, constraints, and success criteria encoded procedurally and not exposed for user modification. Although some benchmarks include natural language annotations or language-conditioned tasks, language is typically treated as documentation or policy input rather than as part of the executable task specification, making it difficult to introduce task variations or alternative notions of success without modifying benchmark code. Recent work has explored complementary directions for scaling evaluation: RoboArena \cite{atreya2025roboarenadistributedrealworldevaluation} democratizes who evaluates and where evaluation occurs through crowd-sourced, double-blind pairwise comparisons over unconstrained real-world tasks, RoboColosseum~\cite{nguyen2026robocolosseum} evaluates physical intelligence at scale in the wild, while Polaris \cite{jain2025polarisscalablerealtosimevaluations} improves the fidelity and scalability of simulation-based evaluation via real-to-sim scene reconstruction, but retains fixed, expert-authored tasks and success criteria. In contrast, our work focuses on democratizing what is evaluated by enabling users to author, modify, and refine executable task specifications through language, while preserving structure, reproducibility, and comparability.

\subsection{LLM-Based Task and Environment Generation}

\looseness=-1
Recent work has explored using large language models to generate robotic tasks, environments, rewards, or curricula at scale. Systems such as GenSim \cite{wang2023gensim}, Gen2Sim \cite{katara2023gen2simscalingrobotlearning}, RoboGen \cite{wang2024robogenunleashinginfinitedata}, and AnyTask \cite{gong2026anytaskautomatedtaskdata} leverage LLMs to synthesize tasks or simulation assets, while Eureka \cite{ma2024eurekahumanlevelrewarddesign} and Eurekaverse \cite{liang2024eurekaverseenvironmentcurriculumgeneration} use language models to automatically generate reward functions or learning curricula. These approaches primarily target data generation and training diversity, rather than evaluation itself: generated tasks are treated as inputs to learning pipelines, and the task space is not exposed to users as a controllable or interpretable evaluation interface. Task generation is typically decoupled from mechanisms for enforcing reproducibility, tracking task lineage, or systematically relating task variations to evaluation outcomes. Language has also been used to guide robot behavior at execution time, as in SayCan \cite{ahn2022icanisay} and Code as Policies \cite{liang2023codepolicieslanguagemodel}, where it serves as a high-level planning or control signal while task definitions and success criteria remain fixed and externally specified. Most closely related, RoboPlayground~\cite{wang2026roboplayground} compiles natural-language instructions into executable task families within a single structured block-manipulation domain; \methodname extends this idea to multiple existing manipulation frameworks and a persistent, shared task repository. In contrast to these task-generation systems, our work treats language as a first-class interface for evaluation: natural language instructions are compiled into structured, executable task specifications with explicit asset definitions, initialization distributions, and success predicates, enabling users to author reproducible families of semantically related evaluation tasks that support controlled variation and systematic comparison.

\section{Methods}

\looseness=-1
In this section, we will describe the task generation system and show the extensibility of the language-driven agent harness to MuJoCo frameworks. We explain how the system captures human intent and uses a combination of LLM agents and native framework infrastructure to translate and fully validate this into task-specific logic as an executable artifact.

\subsection{Domain and Task Representations} % 1/4 of a page length 
\label{sec:task_representation}
\looseness=-1

Our framework captures human intent by treating natural language as an
executable interface for task specification. As a preliminary to authoring
new tasks, a domain specifies a structured, controllable environment to author tasks:
\begin{equation}
D = \bigl(M, P, \mathcal{F}, \mathcal{A}, K\bigr),
\label{eq:domain_tuple}
\end{equation}
where $M$ is the simulation framework, $P$ is its preset scene,
$\mathcal{F}=\{f_1,\ldots,f_N\}$ is the asset inventory,
$\mathcal{A}$ is the catalog of available object types, whether statically fixed or
spawnable, and $K$ is the chosen robot. These variables are bundled together as a configuration file to define a family of
candidate tasks $\mathcal{T}(D)$.

Given a language request, the agent constructs one task
$t\in\mathcal{T}(D)$ as
\begin{equation}
t = \bigl(\mathcal{F}_t,\mathcal{A}_t,\rho_0,G,\ell,\mathcal{W}_t\bigr),
\label{eq:task_tuple}
\end{equation}
where $\mathcal{F}_t\subseteq\mathcal{F}$ selects task-relevant fixtures (static assets),
$\mathcal{A}_t$ is a multiset of object instances drawn from the catalog,
$\rho_0$ is the initial-state distribution induced by a seeded reset
procedure, $G:\mathcal{S}\to\{0,1\}$ evaluates success conditions, and
$\ell$ is the instruction fed to the policy at test time.

The placement workspace $\mathcal{W}_t$ collects the surface regions required to transition from an initial state to the goal state while maintaining feasible reach for the robot, such as transitioning a bowl from the counter to the adjacent sink. For a horizontal support surface $f$, its placement region is

\begin{equation}
\mathcal{W}_f =
\bigl\{(x,y,h(f))\in\mathbb{R}^3 \mid (x,y)\in B_f\bigr\},
\label{eq:surface_workspace}
\end{equation}
where $B_f$ is the usable horizontal planar region and $h(f)$ is the fixture's surface (support) height measured from the instantiated scene. Placements for assets that have interior cavities also use measured regions inside the selected asset.
These regions specify placement locations, considering for object size, orientation, and robot reachability.

\subsection{Task Authoring}
\label{sec:task_authoring}
\looseness=-1

\textbf{Agent Scaffolding}. Given a task $t$ as defined in \ref{sec:task_representation}, the task is fed into a Vision-Language Model (VLM) agent packaged with skills and a multi-tool interface for orchestrating privileged access in simulation. The skills directory acts as a scaffold to help guide the agent during open-ended exploration inside the hosted simulation framework. A primary skill document orchestrates a structured workflow, strategies for tool and subagent execution, and self-feedback loops while still preserving general reasoning. Subagents with their own individual skills build out different facets of the task, including discovering framework context and building out a framework adapter to represent native authoring patterns, creating task-specific logic to define the goal and failure definitions, sampling feasible robot-workspace regions to spawn the assets in the initial and goal states, and executable validation. The tools are made general-purpose to probe inside simulation and retrieve data in episodes, e.g., retrieving asset properties (pose, bounding boxes, joints, sites), robot state, and settling physics. 

\textbf{Hybrid-Authoring}. We design a hybrid authoring strategy gated between template-based and  LLM-based code generation. Modular template-based approaches can effectively model tasks with simple relational predicates (On, Beside, Rotate) when the task supports them. These can model the task logic by deterministically measuring scene properties like object bounding boxes and workspace footprints to apply spatial relations so that the task goal can be defined without invoking LLM tokens and relying on an agent to author the task logic. However, complex tasks that cannot be modeled by available relational predicates--the target letter is on the top face of the cube--require the agent to author task logic, where the task authoring process benefits from the native framework APIs that the agent autonomously picks up. The VLM agent gates these two strategies to leverage functional consistency, bridging deterministic templates and LLM coding agents for broader coverage.

\textbf{Scene Construction}. Given the created task definition, the objective is for the VLM agent to load the selected scene $P$ and sample a measured workspace $\mathcal{W}_f$ compatible with the robot base $K$. The selected strategy is left open to the VLM agent whether to use native framework methods or general shared simulation APIs built into the simulation pipeline. For instance, in MolmoSpaces~\cite{kim2026molmospaces}, the framework provides its own checks for reachability with inverse kinematics implementation, samples robot positions based on an occupancy map, and samples object placements with workspace measurements to validate candidates when available; the skills encourage the agent to leverage native tools for consistent authoring in the framework.  

\subsection{Logical Validation}
\label{sec:task_validation}
\looseness=-1
Language-defined tasks are only meaningful if they are both executable and physically realizable. Each synthesized task implementation is therefore subjected to a multi-stage validation pipeline before being admitted as a task artifact.

\textbf{Code Syntax.} The natural output of the agent is represented through Python-based simulation code in MuJoCo. Therefore, the natural first objective of validation is to enforce mechanical software checks independent of the requested task instruction. The generated task code is subjected to static analysis to detect syntactic errors and forbidden patterns, compiled in an isolated execution environment to detect import and definition errors, and instantiated in simulation to detect runtime failures while stepping physics in the episode.

\textbf{Physical constraints.} After code checks are done to validate that the output can be stepped in simulation, we prove the initial state proposed is physically valid and compliant with our quality factors for evaluation. This includes ensuring episode resets provided by testing seeded distributions of asset poses in the initial state, tabletop objects are stable and settled onto the desired surfaces, assets do not initially collide when spawned into the scene, and lastly, all spawnable assets within the chosen workspace region are reachable from the robot through inverse kinematics.

\textbf{Goal-state verification.} To ensure that the defined task success is physically plausible, the agent attempts to build a goal configuration where its objective optimizes to detect success directly in a simulation episode. The agent spawns a test scene with robot actions frozen and builds a goal configuration by sampling placement candidates and simulating timesteps forward to allow contacts to settle. The success predicate $G$ must evaluate to true after settling and remain true over an extended horizon, ensuring that the goal configuration is both achievable and stable under the simulator’s physics model.

\textbf{Iterative repair.}
\looseness=-1
Self-feedback loops are embedded throughout the authoring pipeline. The skills that scaffold the agent's reasoning provides guidance to diagnose and make targeted corrections using the general set of tools probing simulation, state such as assets' geometric properties, joints, contacts, and poses. Repairs may adjust object placements, relax geometric constraints, or rewrite components of the success predicate, depending on the nature of the failure fed back to the agent. The validation pipeline is then reran every time the task code is modified until all checks pass, guaranteeing that tasks satisfy executability and physical consistency. 

\subsection{Difficulty-Calibrated Evaluation}
\label{sec:difficulty_calibration}
As the task repository expands, policies may be evaluated on different subsets of tasks. To account for differences in task difficulty, we adopt a Rasch model~\cite{rasch1960probabilistic} that jointly estimates policy ability and task difficulty from observed evaluation outcomes.

\textbf{Policy and task ratings.} We associate each policy $i$ with a latent ability $\theta_i$ and each task $j$ with a difficulty $b_j$. Given $s_{ij}$ successful episodes out of $n_{ij}$ trials, we model
\begin{equation}
s_{ij}\sim\mathrm{Binomial}(n_{ij},p_{ij}),\qquad
p_{ij}=\sigma(\theta_i-b_j),
\label{eq:rasch}
\end{equation}
where $\sigma$ is the logistic function. Abilities and difficulties are estimated through maximum a posteriori inference over observed policy--task pairs, with Gaussian priors to regularize estimates under sparse successes. Each framework is calibrated independently.

For interpretability, we express policy ability on an Elo-style rating scale~\cite{elo1978rating},
\begin{equation}
R_i=1000+\frac{400}{\ln 10}(\theta_i-\mu_{\mathrm{ref}}),
\label{eq:elo_scale}
\end{equation}
where $\mu_{\mathrm{ref}}$ denotes a reference ability. A difference of 400 rating points corresponds to a tenfold difference in predicted odds of task success.

\textbf{Adaptive task selection.} Given calibrated task difficulties and a current estimate of policy ability, we prioritize tasks that provide the greatest expected Fisher information~\cite{lord1980applications},
\begin{equation}
j^*=\arg\max_{j\in\mathcal{T}_{\mathrm{unseen}}}
n_{ij}\,p_{ij}(1-p_{ij}).
\label{eq:fisher_selection}
\end{equation}
After evaluating the selected task, we update the policy's ability estimate and repeat until the evaluation budget is exhausted. This prioritizes tasks near a policy's estimated ability rather than those it is almost certain to solve or fail.

\textbf{Extending the task repository.} Newly authored tasks can be calibrated by evaluating previously rated reference policies, linking their difficulty estimates to the existing rating scale. Maintaining a fixed reference scale allows subsequent policies to be evaluated on different subsets without requiring exhaustive reevaluation of previously rated policies.

\section{Experiments and Results}

\looseness=-1
The value of language-driven evaluation depends on whether users can turn new evaluation questions into correctly implemented tasks that reveal policy strengths and limitations. We first examine whether \methodname\ makes task authoring more usable and less demanding than existing interfaces (Sec.~\ref{sec:usability}). Because implementation errors can confound policy assessment, we then evaluate whether automated verification filters out incorrect tasks while retaining valid candidates (Sec.~\ref{sec:verification}). We next investigate whether expanding the repository broadens evaluation coverage across language, visual observations, and motion (Sec.~\ref{sec:diversity}). Building on this task set, we examine how targeted task families and linked variations expose performance differences and failure patterns obscured by aggregate scores (Sec.~\ref{sec:static_tasks}). We then evaluate whether difficulty-calibrated ratings preserve policy rankings under incomplete coverage and enable efficient evaluation of new policies (Sec.~\ref{sec:rasch_results}). Finally, we assess whether relative task difficulty is consistent between simulation and hardware (Sec.~\ref{sec:sim-real}).

\subsection{Accessibility of Task Authoring}
\label{sec:usability}

\begin{table}[t]
\centering
\caption{User study results (N=26). Mean $\pm$ 95\% CI margin. SUS~\cite{brooke1996sus}: 0--100 scale. TLX: unweighted mean of five NASA-TLX~\cite{hart1988development} subscales, normalized to 0--100. Rank: 1=best. Preferred: share selecting each system overall.}
\label{tab:usability_results}
\footnotesize
\resizebox{\columnwidth}{!}{%
\begin{tabular}{lcccc}
\toprule
System & SUS $\uparrow$ & TLX workload $\downarrow$ & Usability rank $\downarrow$ & Preferred (\%) \\
\midrule
GenSim~\cite{wang2023gensim} & 52.5$\pm$9.3 & 41.8$\pm$9.0 & 2.7$\pm$0.2 & 8 \\
Cursor~\cite{cursor_ai} & 68.8$\pm$7.8 & 36.7$\pm$10.4 & 2.0$\pm$0.2 & 23 \\
\methodname\ & \textbf{83.4$\pm$6.9} & \textbf{18.6$\pm$7.7} & \textbf{1.3$\pm$0.3} & \textbf{69} \\
\bottomrule
\end{tabular}%
}
\end{table}

\looseness=-1
\textbf{Experimental setting.}
We compare \methodname\ with GenSim~\cite{wang2023gensim} and Cursor~\cite{cursor_ai} in a within-subjects user study ($N=26$). Each participant uses all three systems to author the same constrained block-building task. We measure perceived usability with the System Usability Scale (SUS)~\cite{brooke1996sus}, workload with a five-subscale composite adapted from NASA-TLX~\cite{hart1988development}, and preference through rankings and a forced-choice selection. The workload composite averages Mental Demand, Temporal Demand, Effort, Frustration, and reversed Performance, normalized to 0--100 with lower scores indicating lower workload. Table~\ref{tab:usability_results} summarizes the results; intervals denote 95\% confidence interval margins.

\looseness=-1
\textbf{The authoring workflow improves perceived usability and reduces workload.}
\methodname\ achieves a SUS score of $83.4 \pm 6.9$, compared with $52.5 \pm 9.3$ for GenSim and $68.8 \pm 7.8$ for Cursor. It also yields lower perceived workload: $18.6 \pm 7.7$, versus $41.8 \pm 9.0$ and $36.7 \pm 10.4$, respectively. Paired Wilcoxon signed-rank tests support both the usability advantage (GenSim: $p<0.001$; Cursor: $p=0.0017$) and the workload reduction (GenSim: $p=0.0007$; Cursor: $p=0.0019$). Preference follows the same pattern: $69\%$ of participants choose \methodname, compared with $23\%$ for Cursor and $8\%$ for GenSim. These results support the accessibility of the workflow for the studied authoring task.

\subsection{Reliability of Generated Evaluation Tasks}
\label{sec:verification}

\looseness=-1
\textbf{Experimental Setting.}
We evaluate the automated verification pipeline against human verification on
397 generated tasks, sampling tasks that both pass and fail the verifier. Each
task receives a pass/fail decision from the automated code and visual review
stages and is independently labeled by a human as correct or incorrect, based
on whether the generated initialization, assets, and success predicate realize
the intended task.

%%%%%%%%%%%%%%%%%%%%%%%%%%%%%%%%%%%%%%%%%%%%%%%%%%%%%%%%%%%%%%%%%%%%%%%%%%%%%%%%
%% The automated verification gate against the human verdict, all domains pooled.
%%
%% A wrapfigure, not a float: at half the 3.4in column the matrix is 1.70in wide
%% and 1.37in tall, and the surrounding paragraph flows past it.  Requires
%% \usepackage{wrapfig} (preamble.tex).
%%
%% Placement rules this depends on -- do not break them:
%%   * the \input must sit BETWEEN paragraphs, immediately before the paragraph
%%     that should wrap, with NO blank line after it.  A blank line makes the
%%     figure jump below that paragraph.
%%   * wrapfig cannot break across a column or page.  If this paragraph lands at
%%     a column end the figure will drift; move the \input a paragraph earlier.
%%
%% The caption is deliberately short.  Every number it used to carry (98.5%,
%% 93.6%, 42.6%, 1.5%, 23 vs 5) is stated in the surrounding prose, and at
%% 1.70in a long caption sets taller than the image itself, which would cost
%% more column space than the smaller figure saves.
%%
%% In-plot text scales to about 5.9pt here, from 8pt at natural size.
%%%%%%%%%%%%%%%%%%%%%%%%%%%%%%%%%%%%%%%%%%%%%%%%%%%%%%%%%%%%%%%%%%%%%%%%%%%%%%%%
\begin{wrapfigure}{r}{0.5\columnwidth}
    \centering
    \includegraphics[width=\linewidth]{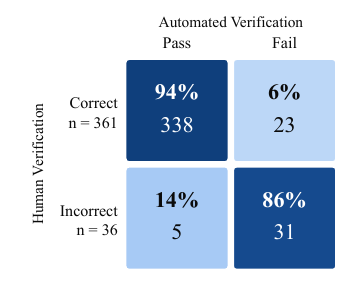}
    \caption{
    \textbf{Automated verification against human adjudication.}
    Rows are the human verification, columns the automated one. Percentages are normalized within each row ($n=361$ correct, $n=36$ incorrect); the count in each cell is the number of tasks.
    }
    \label{fig:gate_vs_human}
\end{wrapfigure}

\looseness=-1
\textbf{Automated verification substantially improves the reliability of the resulting task set.}
Fig.~\ref{fig:gate_vs_human} compares automated verification against human
verification. Among the 343 tasks that pass verification, 338 ($98.5\%$) are
judged correct by human reviewers, indicating that very few faulty tasks remain
after filtering. At the same time, the verifier retains $93.6\%$ of
human-judged correct tasks, showing that this reliability does not require
discarding most usable candidates. Overall, verification produces a task set
that is highly consistent with human judgement while preserving the large
majority of valid tasks.

\looseness=-1
\textbf{Verification errors are conservative, favoring false rejection over false acceptance.}
The two error types have asymmetric costs: accepting an incorrect task introduces
a faulty task into evaluation, whereas rejecting a correct task primarily reduces
throughput. The verifier exhibits this preferable failure mode: only 5 incorrect
tasks pass verification, compared with 23 correct tasks that are rejected.
Accordingly, while $42.6\%$ of rejected tasks are actually usable, only $1.5\%$
of tasks that pass verification are incorrect. This asymmetry prioritizes the
reliability of the benchmark over retaining every valid generated task.

\subsection{Growth and Diversity of Evaluation Coverage}
\label{sec:diversity}
\providecommand{\dvlegA}[1]{\includegraphics[trim=171.0 5.99 166.4 4.72,clip,width=0.3450\linewidth]{#1}}
\providecommand{\dvlegB}[1]{\includegraphics[trim=143.3 5.99 144.4 4.72,clip,width=0.4415\linewidth]{#1}}
\providecommand{\dvgrow}[1]{\includegraphics[trim=0 9.90 0 3.60,clip,width=0.245\linewidth]{#1}}
\providecommand{\dvumap}[1]{\includegraphics[trim=0 16.20 0 1.80,clip,width=0.245\linewidth]{#1}}

\begin{figure*}[t]
    \centering
    \begin{minipage}{.9\textwidth}
    \centering

    % --- Top row: diversity growth under nested domain pools ----------------
    \dvlegB{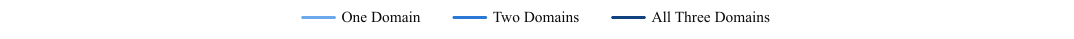}\\
    \dvgrow{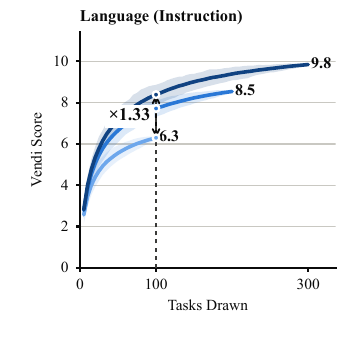}\hfill
    \dvgrow{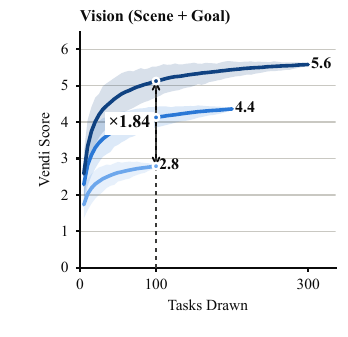}\hfill
    \dvgrow{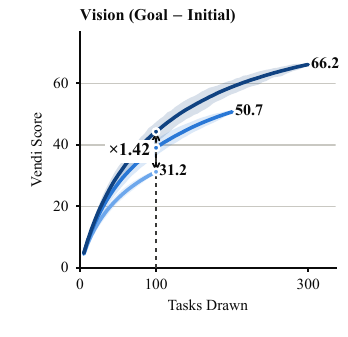}\hfill
    \dvgrow{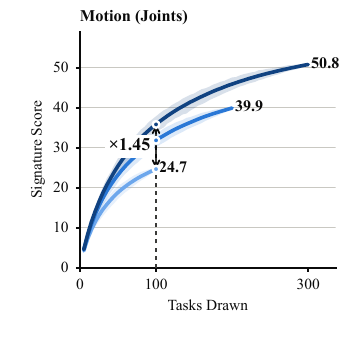}

    \vspace{1pt}

    % --- Bottom row: task-space structure by domain -------------------------
    \dvlegA{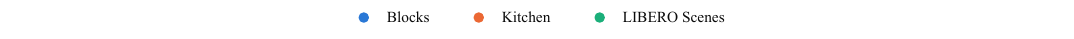}\\
    \dvumap{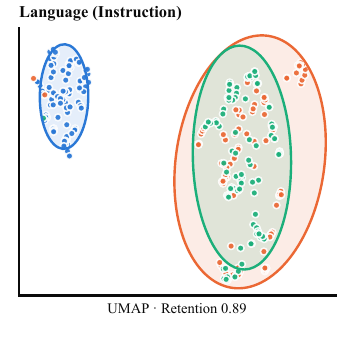}\hfill
    \dvumap{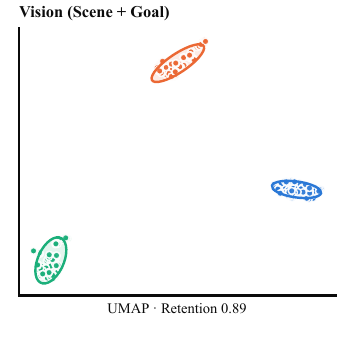}\hfill
    \dvumap{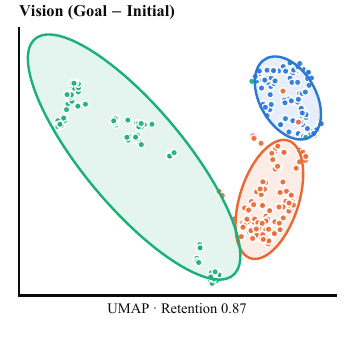}\hfill
    \dvumap{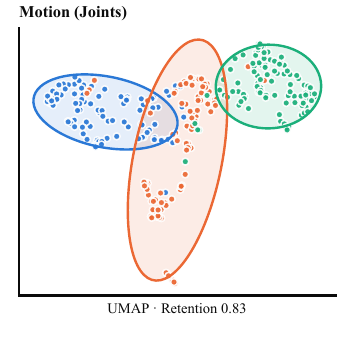}
    \end{minipage}

    \caption{
    \textbf{Task diversity increases as the source pool broadens.}
    Columns measure four aspects of task diversity: language instruction, scene and
    goal appearance, goal-relative visual change, and joint motion.
    \textbf{Top:} diversity when sampling from one, two,
    or all three domains; shaded regions show 95\% confidence intervals across
    draws. Ratios annotate the increase from a single-domain to a three-domain pool at matched task budgets.
    \textbf{Bottom:} UMAP projections of the same tasks, colored by domain, with
    contours containing 80\% of each domain's samples. Visual representations
    separate strongly by domain, motion separates partially, while language shows
    substantial overlap between MolmoSpaces kitchen and LIBERO tasks. All diversity scores are
    computed in the original representation space. Motion uses a signature kernel
    over joint trajectories and is therefore shown on its own score scale.
    }
    \label{fig:diversity_growth}
\end{figure*}

\looseness=-1
\textbf{Experimental setting.}
To determine whether additional tasks broaden evaluation coverage, we analyze 300 tasks generated using three domains: blocks, kitchen, and LIBERO scenes, each contributing exactly 100 tasks. We measure diversity using the Vendi score~\cite{friedman2022vendiscore}, an effective count of distinct samples derived from pairwise similarities, and compare subsets drawn from one, two, or three domains at fixed task counts (Fig.~\ref{fig:diversity_growth}, top). We examine four aspects: language instruction, scene and goal appearance, goal-relative visual change, and robot joint trajectory. Instructions are embedded with Qwen3-Embedding-8B~\cite{zhang2025qwen3embedding}, and rendered initial and goal images with DINOv2~\cite{oquab2024dinov2learningrobustvisual} (ViT-S/14); appearance is the concatenation of the initial and goal embeddings, and goal-relative change their normalized difference, which distinguishes tasks that share a scene but ask for different outcomes. These three aspects use cosine similarity between embeddings, while motion uses a signature kernel over joint trajectories~\cite{sirigiri2026diversityactuallymeasurefast}.

\looseness=-1
\textbf{Source breadth expands coverage at a fixed task budget.}
At a fixed budget of 100 tasks, the three-domain pool yields $1.33\times$, $1.84\times$, $1.42\times$, and $1.45\times$ the diversity of the single-domain reference in language, scene and goal appearance, goal-relative visual change, and motion, respectively. While within a domain, diversity grows as more tasks are added, broadening the source pool further increases the diversity at comparable task counts. This supports the value of accessing multiple task sources through a common authoring workflow: repository size and source breadth make different contributions to measured coverage.

\looseness=-1
\textbf{Instruction diversity captures only part of the expanded coverage.}
The relative gain from combining domains is smallest for language and largest for scene and goal appearance, with substantial gains also present in goal-relative visual change and motion. The projections in Fig.~\ref{fig:diversity_growth} (bottom) qualitatively echo these differences: visual representations separate strongly by domain, language representations overlap more, and motion exhibits both separation and overlap. All diversity scores are computed in the original representation spaces. These measurements support evaluating repository breadth beyond instruction similarity, although domain-specific appearance and robot embodiment may also contribute to the separation.
\looseness=-1
\subsection{Diagnostic Value for Evaluating Generalist Policies}
\label{sec:static_tasks}
\begin{table}[t]
\centering
\begin{minipage}{\columnwidth}
\centering
\caption{\textbf{Diagnostic performance across user-specified task families.} Tasks are grouped into horizon, semantic grounding, articulation and affordance, clutter, and spatial relations. Each cell reports success rate (\%) $\pm$ binomial standard error. Results cover 15 policy--framework combinations and 35{,}000 episodes across 300 tasks, with 10 episodes per task in RoboEval~Blocks and MolmoSpaces~Kitchen and 50 in LIBERO. Overall success is computed over all evaluated episodes within each framework. Darker shading indicates higher success.}
\label{tab:five-hypotheses-300}
\setlength{\tabcolsep}{3pt}
\renewcommand{\arraystretch}{1.15}
\resizebox{\columnwidth}{!}{%
\small
\begin{tabular}{lccccc|c}
\toprule
Method & \hypthead{Horizon} & \hypthead{Semantic\\grounding} & \hypthead{Articulation\\\&~affordance} & \hypthead{Clutter} & \hypthead{Spatial\\relations} & \hypthead{Overall} \\
\midrule
\multicolumn{7}{l}{\textbf{RoboEval~--~Blocks}} \\
MolmoAct2~\cite{fang2026molmoact2} & \pcell{C5DAEB}{8.5}{2.0} & \pcell{EBF2F8}{1.0}{0.7} & \pcell{ADCAE3}{17.0}{2.7} & \pcelld{79A9D1}{45.5}{3.5} & \pcell{BDD5E9}{11.0}{2.2} & \pcell{AECBE3}{16.6}{1.2} \\
MolmoBot~\cite{deshpande2026molmob0t} & \pcell{EBF2F8}{1.0}{0.7} & \pcell{EBF2F8}{1.0}{0.7} & \pcell{D5E4F1}{4.5}{1.5} & \pcell{DDE9F3}{3.0}{1.2} & \pcell{D1E1EF}{5.5}{1.6} & \pcell{DDE9F3}{3.0}{0.5} \\
$\pi_{0.5}$~\cite{intelligence2025pi05visionlanguageactionmodelopenworld} & \pcell{FFFFFF}{0.0}{0.0} & \pcell{FFFFFF}{0.0}{0.0} & \pcell{FFFFFF}{0.0}{0.0} & \pcell{FFFFFF}{0.0}{0.0} & \pcell{FFFFFF}{0.0}{0.0} & \pcell{FFFFFF}{0.0}{0.0} \\
GR00T~N1.7~\cite{nvidia2025gr00tn1openfoundation} & \pcell{DDE9F3}{3.0}{1.2} & \pcell{F1F6FA}{0.5}{0.5} & \pcell{CBDDED}{7.0}{1.8} & \pcell{C5DAEB}{8.5}{2.0} & \pcell{FFFFFF}{0.0}{0.0} & \pcell{D8E6F2}{3.8}{0.6} \\
Cosmos~\cite{agarwal2026cosmos} & \pcell{EBF2F8}{1.0}{0.7} & \pcell{F1F6FA}{0.5}{0.5} & \pcell{FFFFFF}{0.0}{0.0} & \pcell{CEE0EE}{6.0}{1.7} & \pcell{E3EDF5}{2.0}{1.0} & \pcell{E4EDF6}{1.9}{0.4} \\
\midrule
\multicolumn{7}{l}{\textbf{MolmoSpaces~--~Kitchen}} \\
MolmoAct2~\cite{fang2026molmoact2} & \pcell{DAE7F2}{3.5}{1.3} & \pcell{FFFFFF}{0.0}{0.0} & \pcell{D7E5F1}{4.0}{1.4} & \pcell{D1E1EF}{5.5}{1.6} & \pcell{D3E2F0}{5.0}{1.5} & \pcell{D9E7F2}{3.6}{0.6} \\
MolmoBot~\cite{deshpande2026molmob0t} & \pcell{B8D1E7}{13.0}{2.4} & \pcell{E0EBF4}{2.5}{1.1} & \pcell{C2D8EA}{9.5}{2.1} & \pcell{8CB5D8}{33.5}{3.3} & \pcell{E3EDF5}{2.0}{1.0} & \pcell{BAD2E7}{12.1}{1.0} \\
$\pi_{0.5}$~\cite{intelligence2025pi05visionlanguageactionmodelopenworld} & \pcell{F1F6FA}{0.5}{0.5} & \pcell{FFFFFF}{0.0}{0.0} & \pcell{D3E2F0}{5.0}{1.5} & \pcell{FFFFFF}{0.0}{0.0} & \pcell{FFFFFF}{0.0}{0.0} & \pcell{EAF2F8}{1.1}{0.3} \\
GR00T~N1.7~\cite{nvidia2025gr00tn1openfoundation} & \pcell{E3EDF5}{2.0}{1.0} & \pcell{F1F6FA}{0.5}{0.5} & \pcell{E7EFF7}{1.5}{0.9} & \pcell{F1F6FA}{0.5}{0.5} & \pcell{EBF2F8}{1.0}{0.7} & \pcell{EAF2F8}{1.1}{0.3} \\
Cosmos~\cite{agarwal2026cosmos} & \pcell{FFFFFF}{0.0}{0.0} & \pcell{FFFFFF}{0.0}{0.0} & \pcell{D3E2F0}{5.0}{1.5} & \pcell{FFFFFF}{0.0}{0.0} & \pcell{EBF2F8}{1.0}{0.7} & \pcell{E9F1F8}{1.2}{0.3} \\
\midrule
\multicolumn{7}{l}{\textbf{LIBERO}} \\
MolmoAct2~\cite{fang2026molmoact2} & \pcell{A5C5E0}{20.7}{1.3} & \pcell{ECF3F9}{0.9}{0.3} & \pcell{B9D2E7}{12.6}{1.0} & \pcelld{7BAAD2}{44.3}{1.6} & \pcell{C9DCED}{7.4}{0.8} & \pcell{ADCAE3}{17.2}{0.5} \\
$\pi_{0.5}$~\cite{intelligence2025pi05visionlanguageactionmodelopenworld} & \pcell{D2E2F0}{5.2}{0.7} & \pcell{EEF4F9}{0.7}{0.3} & \pcell{D4E3F0}{4.7}{0.7} & \pcell{8EB6D8}{32.4}{1.5} & \pcell{CCDEEE}{6.5}{0.8} & \pcell{C1D7EA}{9.9}{0.4} \\
X-VLA~\cite{zheng2026x} & \pcell{F6F9FC}{0.2}{0.1} & \pcell{F9FBFD}{0.1}{0.1} & \pcell{D0E1EF}{5.6}{0.7} & \pcell{BED5E9}{10.8}{1.0} & \pcell{EDF4F9}{0.8}{0.3} & \pcell{DAE7F2}{3.5}{0.3} \\
VLA-JEPA~\cite{sun2026vla} & \pcell{DAE7F2}{3.5}{0.6} & \pcell{F6F9FC}{0.2}{0.1} & \pcell{ECF3F9}{0.9}{0.3} & \pcell{BED5E9}{10.9}{1.0} & \pcell{EDF4F9}{0.8}{0.3} & \pcell{DBE8F3}{3.3}{0.3} \\
FastWAM~\cite{yuan2026fast} & \pcell{FFFFFF}{0.0}{0.0} & \pcell{FFFFFF}{0.0}{0.0} & \pcell{F1F6FA}{0.5}{0.2} & \pcell{FFFFFF}{0.0}{0.0} & \pcell{F1F6FA}{0.5}{0.2} & \pcell{F6F9FC}{0.2}{0.1} \\
\bottomrule
\end{tabular}%
}
\end{minipage}
\end{table}

%%%%%%%%%%%%%%%%%%%%%%%%%%%%%%%%%%%%%%%%%%%%%%%%%%%%%%%%%%%%%%%%%%%%%%%%%%%%%%%%
%% Per-task results, five capability families.
%% Source: figure-3-gallery/06_wide_times.png (2880x1440, 411 dpi at \textwidth).
%% A vector 06_wide_times.pdf exists alongside it and embeds Times New Roman; swap
%% the extension below if the small type needs to be sharper in print.
%%%%%%%%%%%%%%%%%%%%%%%%%%%%%%%%%%%%%%%%%%%%%%%%%%%%%%%%%%%%%%%%%%%%%%%%%%%%%%%%
\begin{figure*}[t]
    \centering
    \includegraphics[width=\textwidth]{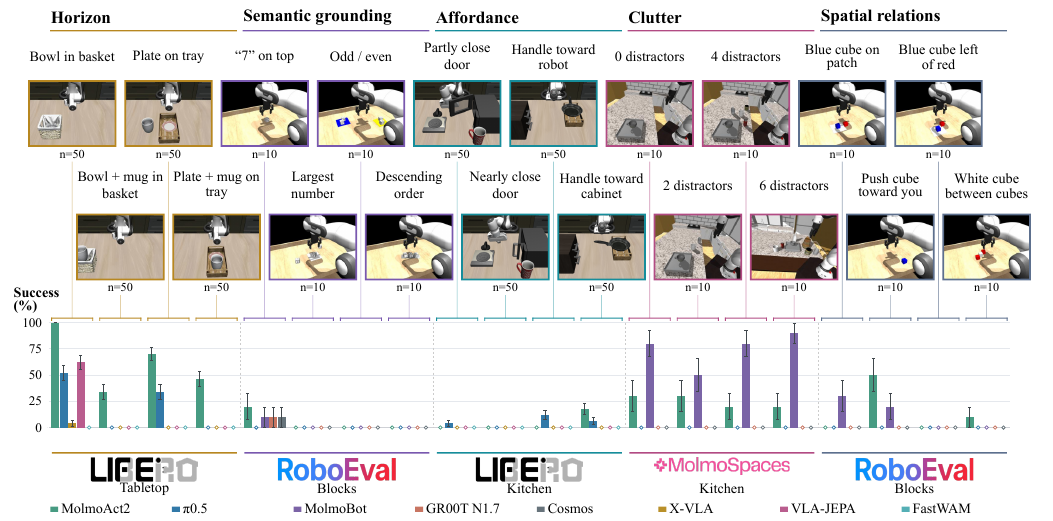}
    \vspace{-1em}
    \caption{
\textbf{Task subsets reveal policy behavior obscured by family-level performance.}
Each panel shows four tasks from one capability family and benchmark setting: horizon (LIBERO Tabletop), semantic grounding (RoboEval Blocks), affordance (LIBERO Kitchen), clutter (MolmoSpaces Kitchen), and spatial relations (RoboEval Blocks).
Horizon compares single- and two-object placement for two object--receptacle pairs; affordance compares partial and near-complete door closure and two handle orientations; and clutter holds the teacup-on-tray goal fixed while increasing distractors.
Semantic-grounding tasks sample related instructions, whereas spatial-relation tasks span distinct relation types and are not intended to represent the full family.
Goal snapshots and per-policy episode counts $n$ appear above the bar groups.
Bars show success rates with $\pm 1$ binomial standard error.
$\circ$ denote evaluated policies with $0\%$ success.
}
    \label{fig:roboplayground_bar_plot}
\end{figure*}

\looseness=-1
\textbf{Experimental setting.}
We examine whether the task repository supports targeted comparisons of policy capabilities and failure patterns. We organize tasks into five families: horizon, semantic grounding, articulation and affordance, clutter, and spatial relations. The evaluation spans RoboEval~Blocks~\cite{wang2025roboevalroboticmanipulationmeets}, MolmoSpaces~Kitchen~\cite{kim2026molmospaces}, and LIBERO~\cite{liu2023liberobenchmarkingknowledgetransfer}, comprising 15 policy--framework combinations and 35{,}000 episodes, with 100 tasks per combination. We evaluate MolmoAct2~\cite{fang2026molmoact2}, MolmoBot~\cite{deshpande2026molmob0t}, $\pi_{0.5}$~\cite{intelligence2025pi05visionlanguageactionmodelopenworld}, GR00T~N1.7~\cite{nvidia2025gr00tn1openfoundation}, Cosmos~\cite{agarwal2026cosmos}, X-VLA~\cite{zheng2026x}, VLA-JEPA~\cite{sun2026vla}, and FastWAM~\cite{yuan2026fast}. Table~\ref{tab:five-hypotheses-300} reports family-level performance, while Fig.~\ref{fig:roboplayground_bar_plot} compares selected variations within each family.

\looseness=-1
\textbf{Task families distinguish shared limitations from policy-specific profiles.}
Overall success does not exceed $17.2\%$ in any evaluated policy--framework combination, but family-level scores reveal distinct performance profiles. On RoboEval~Blocks, MolmoAct2 achieves $16.6\%$ overall success, ranging from $1.0\%$ on semantic-grounding tasks to $45.5\%$ on clutter tasks. Semantic grounding remains a shared limitation, with no policy exceeding $2.5\%$ in any framework. By contrast, clutter produces the largest between-policy spread in each framework: $45.5$, $33.5$, and $44.3$ percentage points on Blocks, Kitchen, and LIBERO, respectively. The decomposition therefore separates families with near-universal failure from those that discriminate among policies.

\looseness=-1
\textbf{Linked variations reveal policy sensitivities within task families.}
The task comparisons in Fig.~\ref{fig:roboplayground_bar_plot} provide finer resolution than family averages. Adding a second placement reduces average success from $20.8\%$ to $9.2\%$ on the tray task and from $43.6\%$ to $6.8\%$ on the basket task, exposing difficulties with multi-object placement. Affordance tasks reveal contrasting sensitivities to object orientation: changing the frying-pan handle orientation increases MolmoAct2's success from $0\%$ to $18\%$ but reduces $\pi_{0.5}$'s from $12\%$ to $6\%$. In the clutter sequence, MolmoBot maintains $50$--$90\%$ success across distractor levels, whereas MolmoAct2 achieves $20$--$30\%$, with neither exhibiting a clear monotonic decline. Spatial tasks reveal sensitivity to the specified relation, with MolmoAct2 achieving $50\%$ on moving the cube toward the robot but only $10\%$ on placing it between two cubes. Semantic-grounding variants are less discriminative, with occasional success at digit identification but universal failure on comparison, parity, and ordering. Together, these comparisons expose policy-specific sensitivities and shared limitations that are obscured by family-level scores.

\looseness=-1
\textbf{Policy rankings depend on the evaluation setting.}
MolmoAct2 leads RoboEval~Blocks and LIBERO at $16.6\%$ and $17.2\%$ overall success, respectively, but reaches only $3.6\%$ on MolmoSpaces~Kitchen, where MolmoBot leads at $12.1\%$. Because tasks, environments, and control interfaces differ across frameworks, these changes cannot be attributed to any one factor. They show why conclusions about policy performance should be tied to the evaluated setting and motivate using the shared workflow to investigate behavior across multiple settings.

\subsection{Difficulty-Calibrated Policy Comparison}
\label{sec:rasch_results}
\begin{figure*}[t]
    \centering
    \includegraphics[width=\textwidth]{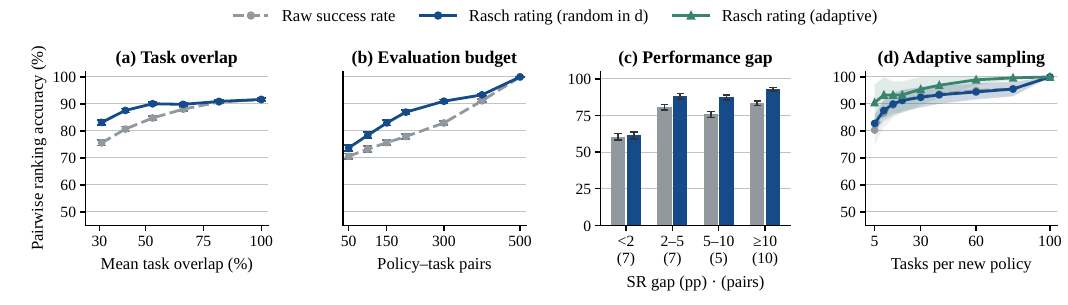}
    \vspace{-1em}
    \caption{
\textbf{Difficulty-calibrated ratings enable efficient policy ranking across heterogeneous task sets.}
Pairwise ranking accuracy relative to exhaustive evaluation as a function of (a) mean task overlap between policies, (b) number of evaluated policy--task pairs, (c) differences in full-repository policy success rates, and (d) evaluation budget for a new policy under random and adaptive task sampling.
Each policy evaluates 30 tasks in (a, c), with parentheses in (c) indicating the number of distinct policy pairs.
Panel (d) uses task difficulties calibrated from previously evaluated policies.
Error bars and shaded regions denote $95\%$ confidence intervals over 300 task-sampling repetitions (a--c) and held-out policy evaluations (d).
}
    \label{fig:rasch_ranking}
\end{figure*}

\looseness=-1
\textbf{Experimental setting.}
We assess whether difficulty calibration preserves policy rankings under incomplete evaluation coverage by subsampling exhaustive evaluation results within each framework. We compare raw success rates and Rasch ratings using pairwise ranking accuracy relative to exhaustive success-rate rankings, varying task overlap, evaluation budget, and policy performance gaps. To assess adaptive evaluation, we hold out individual policies, calibrate task difficulties using the remaining policies, and compare random and Fisher-information-based task selection using the same Rasch estimator.

\looseness=-1
\textbf{Difficulty-calibrated ratings enable efficient policy comparison across heterogeneous task subsets.}
At $31\%$ mean task overlap, Rasch ratings improve pairwise ranking accuracy from $75.6\%$ to $83.2\%$, with the advantage diminishing as evaluation coverage becomes more similar (Fig.~\ref{fig:rasch_ranking}a). Rasch ratings achieve $91\%$ ranking accuracy with 300 observed policy--task pairs, compared with 400 using raw success rates, reducing evaluation requirements by $25\%$ (Fig.~\ref{fig:rasch_ranking}b). Across policy pairs separated by more than two percentage points in exhaustive success rate, difficulty calibration improves ranking accuracy by $7.6$--$11.6$ percentage points, although distinguishing closely performing policies remains challenging (Fig.~\ref{fig:rasch_ranking}c).

\looseness=-1
\textbf{Adaptive task selection further improves evaluation efficiency for new policies.}
Leveraging previously calibrated task difficulties, adaptive sampling achieves approximately $95\%$ ranking accuracy with 30 tasks, compared with 60 under random sampling (Fig.~\ref{fig:rasch_ranking}d). These results demonstrate that difficulty calibration not only supports comparisons under incomplete evaluation coverage but also guides the selection of informative tasks for newly introduced policies.

\subsection{Simulation-to-Real Validation}
\label{sec:sim-real}
%%%%%%%%%%%%%%%%%%%%%%%%%%%%%%%%%%%%%%%%%%%%%%%%%%%%%%%%%%%%%%%%%%%%%%%%%%%%%%%%
%% Sim-to-real: the paired scene beside the rank-ordering scatter.
%%
%% Single column.  The two source images have very different aspect ratios
%% (1.79 vs 0.93), so both are included by HEIGHT rather than width -- that is
%% what makes the two panels line up.  Change \simrealheight alone to resize the
%% row; the widths follow.  At 1.23in the panels are 2.20in + 1.11in = 3.31in,
%% inside the 3.4in ieeeconf column with room for the gutter.
%%
%% NOTE: the scatter is only 1.11in wide here.  Its type was enlarged when the
%% panel was re-rendered, which is what keeps it readable.  For a two-column
%% version,
%% change figure -> figure*, \columnwidth -> \textwidth below, and set
%% \simrealheight to 2.5in.
%%%%%%%%%%%%%%%%%%%%%%%%%%%%%%%%%%%%%%%%%%%%%%%%%%%%%%%%%%%%%%%%%%%%%%%%%%%%%%%%
\ifdefined\simrealheight\else\newlength{\simrealheight}\fi
\setlength{\simrealheight}{1.23in}

\begin{figure}[t]
    \centering
    \includegraphics[height=\simrealheight]{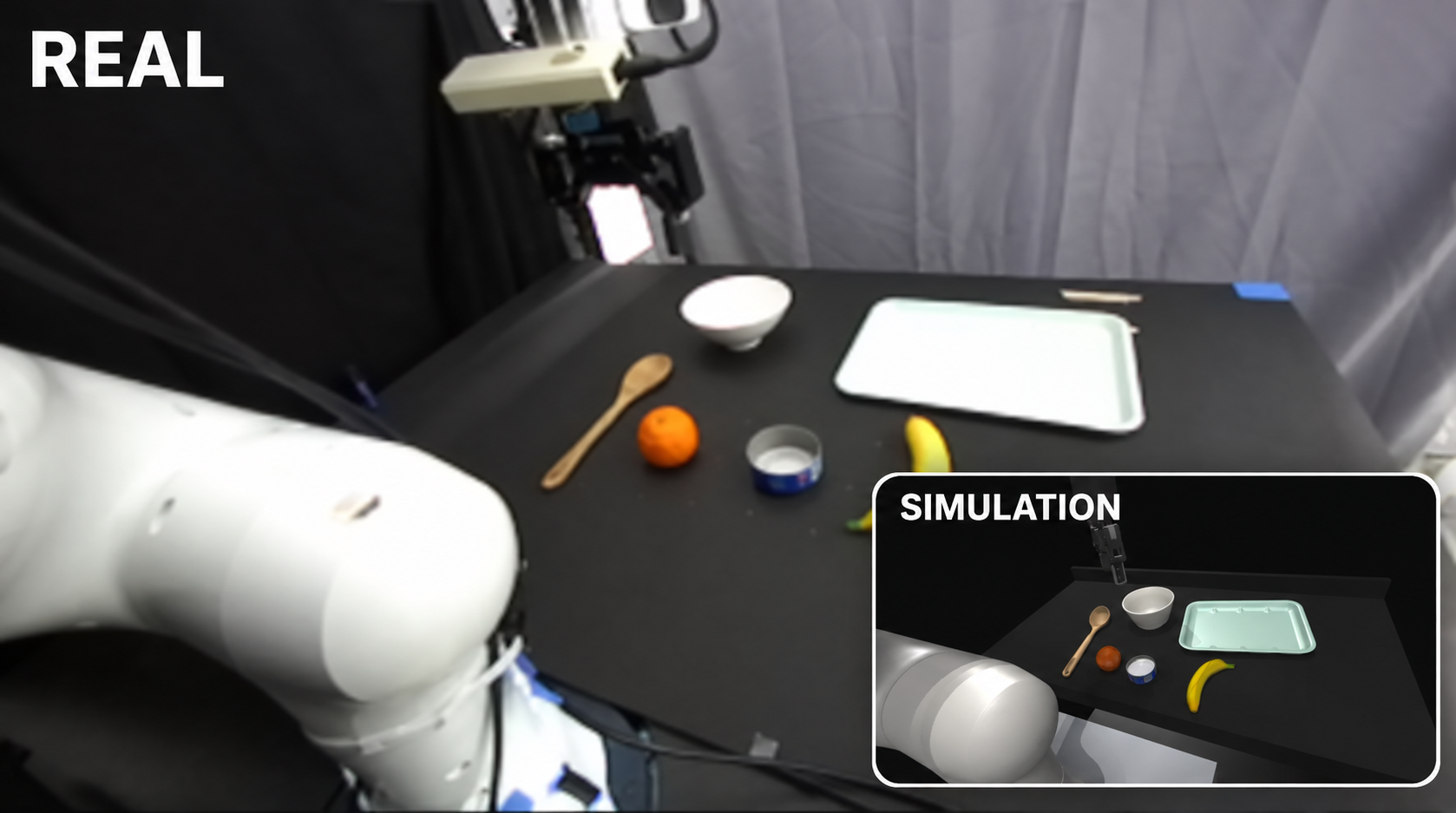}\hfill
    \includegraphics[height=\simrealheight]{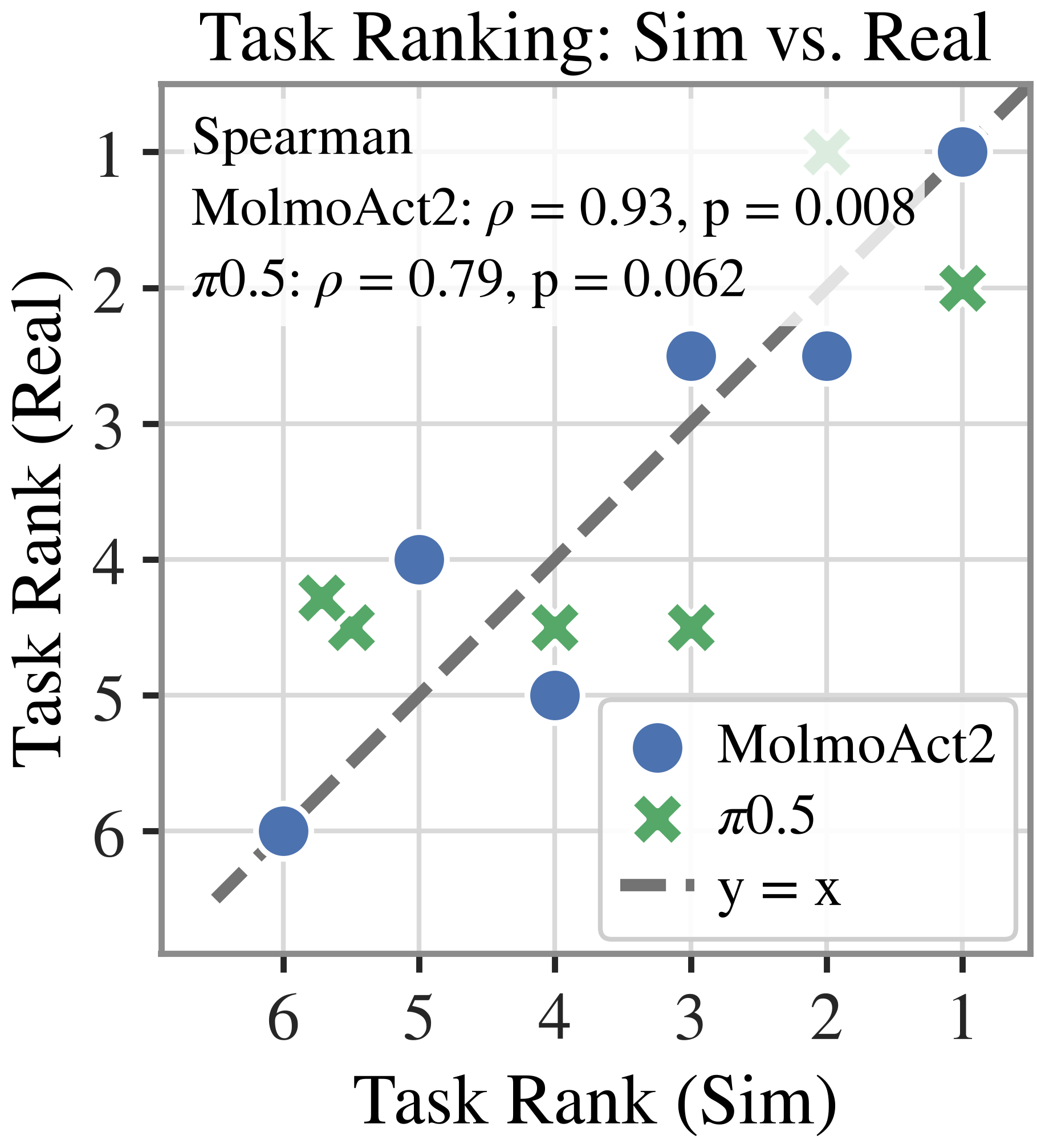}
    \caption{
    \textbf{Task difficulty ordering transfers from simulation to hardware.}
    \textbf{Left:} a real tabletop scene and the \methodname~scene reconstructed to match it, sharing object set, layout, and camera pose.
    \textbf{Right:} each task's difficulty rank in simulation against its rank on the real robot, for two policies; rank 1 is the easiest task and the dashed line is $y=x$.
    Ordering is preserved for MolmoAct2 (Spearman $\rho = 0.93$, $p = 0.008$) and more weakly for $\pi_{0.5}$ ($\rho = 0.79$, $p = 0.062$), whose tasks tie across the middle of the range.
    }
    \label{fig:sim_real}
\end{figure}

\looseness=-1
\textbf{Experimental setting.}
We investigate whether the relative difficulty of simulation-authored tasks is informative on hardware. We reconstruct a real tabletop scene in \methodname, matching its object set, layout, and camera pose (Fig.~\ref{fig:sim_real}, left), and evaluate MolmoAct2 and $\pi_{0.5}$ on six tasks in both simulation and the real world. Figure~\ref{fig:sim_real} (right) compares task difficulty rankings, with rank 1 denoting the easiest task.

\looseness=-1
\textbf{Relative task difficulty shows agreement across simulation and hardware.}
MolmoAct2 exhibits strong rank agreement (Spearman $\rho=0.93$, $p=0.008$). $\pi_{0.5}$ shows a positive but less conclusive association ($\rho=0.79$, $p=0.062$), with several tasks tied in the middle of the ranking. These results provide initial evidence that relative difficulty can persist across simulation and hardware for the tested tasks, particularly for MolmoAct2, demonstrating the value and potential of leveraging simulation-based evaluations for policy assessment.

\section{Conclusion and Discussion}
\looseness=-1
We introduced \methodname, a language-driven harness that makes robotic manipulation evaluation continuously extensible. By separating evaluation intent from framework-specific implementation, \methodname enables users to translate new evaluation questions into verified, reusable task artifacts across existing simulation frameworks. Our results demonstrate that expanding the task repository broadens measured evaluation diversity, targeted task families expose policy-specific capabilities and limitations obscured by aggregate scores, and difficulty-calibrated ratings improve policy comparison under incomplete evaluation coverage. Together, these findings suggest a path toward robotic evaluation that evolves alongside policy capabilities, rather than remaining constrained by the behaviors anticipated at benchmark design time.

\textbf{Limitations and Future Work.} The current validation pipeline provides a foundation for ensuring the functional quality of generated tasks through automated checks. Building on this foundation, future work can extend validation to incorporate robot policies in the loop, enabling richer evaluation of semantic fidelity and temporal behavior. Integrating vision tools and part-segmentation methods may further strengthen the association between asset geometry, semantic parts, and manipulation affordances. These automated capabilities can also be complemented by post-hoc human-in-the-loop review, allowing users to assess whether generated task artifacts capture the intended language instructions.

%%%%%%%%%%%%%%%%%%%%%%%%%%%%%%%%%%%%%%%%%%%%%%%%%%%%%%%%%%%%%%%%%%%%%%%%%%%%%%%%

%%%%%%%%%%%%%%%%%%%%%%%%%%%%%%%%%%%%%%%%%%%%%%%%%%%%%%%%%%%%%%%%%%%%%%%%%%%%%%%%

\balance
{
\small
\bibliographystyle{IEEEtran}
\bibliography{references}

\begin{thebibliography}{10}
\providecommand{\url}[1]{#1}
\csname url@samestyle\endcsname
\providecommand{\newblock}{\relax}
\providecommand{\bibinfo}[2]{#2}
\providecommand{\BIBentrySTDinterwordspacing}{\spaceskip=0pt\relax}
\providecommand{\BIBentryALTinterwordstretchfactor}{4}
\providecommand{\BIBentryALTinterwordspacing}{\spaceskip=\fontdimen2\font plus
\BIBentryALTinterwordstretchfactor\fontdimen3\font minus
  \fontdimen4\font\relax}
\providecommand{\BIBforeignlanguage}[2]{{%
\expandafter\ifx\csname l@#1\endcsname\relax
\typeout{** WARNING: IEEEtran.bst: No hyphenation pattern has been}%
\typeout{** loaded for the language `#1'. Using the pattern for}%
\typeout{** the default language instead.}%
\else
\language=\csname l@#1\endcsname
\fi
#2}}
\providecommand{\BIBdecl}{\relax}
\BIBdecl

\bibitem{kim2026molmospaces}
Y.~Kim, W.~Pumacay, O.~Rayyan \emph{et~al.}, ``{MolmoSpaces}: A large-scale
  open ecosystem for robot navigation and manipulation,'' 2026,
  arXiv:2602.11337.

\bibitem{liu2023liberobenchmarkingknowledgetransfer}
B.~Liu, Y.~Zhu, C.~Gao \emph{et~al.}, ``{LIBERO}: Benchmarking knowledge
  transfer for lifelong robot learning,'' 2023, arXiv:2306.03310.

\bibitem{wang2025roboevalroboticmanipulationmeets}
Y.~R. Wang, C.~Ung, C.~Tan \emph{et~al.}, ``{RoboEval}: Where robotic
  manipulation meets structured and scalable evaluation,'' 2025,
  arXiv:2507.00435.

\bibitem{james2019rlbenchrobotlearningbenchmark}
S.~James, Z.~Ma, D.~R. Arrojo, and A.~J. Davison, ``{RLBench}: The robot
  learning benchmark \& learning environment,'' 2019, arXiv:1909.12271.

\bibitem{nasiriany2024robocasalargescalesimulationeveryday}
S.~Nasiriany, A.~Maddukuri, L.~Zhang \emph{et~al.}, ``{RoboCasa}: Large-scale
  simulation of everyday tasks for generalist robots,'' 2024, arXiv:2406.02523.

\bibitem{mu2021maniskillgeneralizablemanipulationskill}
T.~Mu, Z.~Ling, F.~Xiang \emph{et~al.}, ``{ManiSkill}: Generalizable
  manipulation skill benchmark with large-scale demonstrations,'' 2021,
  arXiv:2107.14483.

\bibitem{pumacay2024colosseumbenchmarkevaluatinggeneralization}
W.~Pumacay, I.~Singh, J.~Duan, R.~Krishna, J.~Thomason, and D.~Fox, ``{THE
  COLOSSEUM}: A benchmark for evaluating generalization for robotic
  manipulation,'' 2024, arXiv:2402.08191.

\bibitem{kiela2021dynabenchrethinkingbenchmarkingnlp}
D.~Kiela, M.~Bartolo, Y.~Nie \emph{et~al.}, ``{Dynabench}: Rethinking
  benchmarking in {NLP},'' 2021, arXiv:2104.14337.

\bibitem{white2025livebench}
C.~White, S.~Dooley, M.~Roberts \emph{et~al.}, ``{LiveBench}: A challenging,
  contamination-limited {LLM} benchmark,'' in \emph{International Conference on
  Learning Representations}, vol. 2025, 2025, pp. 91\,595--91\,631.

\bibitem{cobbe2020leveraging}
K.~Cobbe, C.~Hesse, J.~Hilton, and J.~Schulman, ``Leveraging procedural
  generation to benchmark reinforcement learning,'' in \emph{International
  Conference on Machine Learning}.\hskip 1em plus 0.5em minus 0.4em\relax PMLR,
  2020, pp. 2048--2056.

\bibitem{wang2023gensim}
L.~Wang, Y.~Ling, Z.~Yuan \emph{et~al.}, ``{GenSim}: Generating robotic
  simulation tasks via large language models,'' \emph{arXiv preprint
  arXiv:2310.01361}, 2023.

\bibitem{wang2024robogenunleashinginfinitedata}
Y.~Wang, Z.~Xian, F.~Chen \emph{et~al.}, ``{RoboGen}: Towards unleashing
  infinite data for automated robot learning via generative simulation,'' 2024,
  arXiv:2311.01455.

\bibitem{li2024behavior1khumancenteredembodiedai}
C.~Li, R.~Zhang, J.~Wong \emph{et~al.}, ``{BEHAVIOR-1K}: A human-centered,
  embodied {AI} benchmark with 1,000 everyday activities and realistic
  simulation,'' 2024, arXiv:2403.09227.

\bibitem{li2024evaluatingrealworldrobotmanipulation}
X.~Li, K.~Hsu, J.~Gu \emph{et~al.}, ``Evaluating real-world robot manipulation
  policies in simulation,'' 2024, arXiv:2405.05941.

\bibitem{atreya2025roboarenadistributedrealworldevaluation}
P.~Atreya, K.~Pertsch, T.~Lee \emph{et~al.}, ``{RoboArena}: Distributed
  real-world evaluation of generalist robot policies,'' 2025, arXiv:2506.18123.

\bibitem{nguyen2026robocolosseum}
T.~S. Nguyen, Y.~R. Wang, S.~Shailesh \emph{et~al.}, ``{RoboColosseum}:
  Evaluating physical intelligence at scale in-the-wild,'' 2026,
  arXiv:2611.02497.

\bibitem{jain2025polarisscalablerealtosimevaluations}
A.~Jain, M.~Zhang, K.~Arora \emph{et~al.}, ``{PolaRiS}: Scalable real-to-sim
  evaluations for generalist robot policies,'' 2025, arXiv:2512.16881.

\bibitem{katara2023gen2simscalingrobotlearning}
P.~Katara, Z.~Xian, and K.~Fragkiadaki, ``{Gen2Sim}: Scaling up robot learning
  in simulation with generative models,'' 2023, arXiv:2310.18308.

\bibitem{gong2026anytaskautomatedtaskdata}
R.~Gong, X.~Zhang, J.~Shang \emph{et~al.}, ``{AnyTask}: an automated task and
  data generation framework for advancing sim-to-real policy learning,'' 2026,
  arXiv:2512.17853.

\bibitem{ma2024eurekahumanlevelrewarddesign}
Y.~J. Ma, W.~Liang, G.~Wang \emph{et~al.}, ``{Eureka}: Human-level reward
  design via coding large language models,'' 2024, arXiv:2310.12931.

\bibitem{liang2024eurekaverseenvironmentcurriculumgeneration}
W.~Liang, S.~Wang, H.-J. Wang, O.~Bastani, D.~Jayaraman, and Y.~J. Ma,
  ``{Eurekaverse}: Environment curriculum generation via large language
  models,'' 2024, arXiv:2411.01775.

\bibitem{ahn2022icanisay}
M.~Ahn, A.~Brohan, N.~Brown \emph{et~al.}, ``Do as {I} can, not as {I} say:
  Grounding language in robotic affordances,'' 2022, arXiv:2204.01691.

\bibitem{liang2023codepolicieslanguagemodel}
J.~Liang, W.~Huang, F.~Xia \emph{et~al.}, ``{Code as Policies}: Language model
  programs for embodied control,'' 2023, arXiv:2209.07753.

\bibitem{wang2026roboplayground}
Y.~R. Wang, C.~Ung, E.~Gubarev, C.~Tan, S.~Srinivasa, and D.~Fox,
  ``{RoboPlayground}: Democratizing robotic evaluation through structured
  physical domains,'' 2026, arXiv:2604.05226.

\bibitem{rasch1960probabilistic}
G.~Rasch, \emph{Probabilistic Models for Some Intelligence and Attainment
  Tests}.\hskip 1em plus 0.5em minus 0.4em\relax Copenhagen: Danish Institute
  for Educational Research, 1960.

\bibitem{elo1978rating}
A.~E. Elo, \emph{The Rating of Chessplayers, Past and Present}.\hskip 1em plus
  0.5em minus 0.4em\relax New York: Arco Publishing, 1978.

\bibitem{lord1980applications}
F.~M. Lord, \emph{Applications of Item Response Theory to Practical Testing
  Problems}.\hskip 1em plus 0.5em minus 0.4em\relax Hillsdale, NJ: Lawrence
  Erlbaum Associates, 1980.

\bibitem{brooke1996sus}
J.~Brooke \emph{et~al.}, ``{SUS}: A quick and dirty usability scale,''
  \emph{Usability Evaluation in Industry}, vol. 189, no. 194, pp. 4--7, 1996.

\bibitem{hart1988development}
S.~G. Hart and L.~E. Staveland, ``Development of {NASA}-{TLX} (task load
  index): Results of empirical and theoretical research,'' in \emph{Advances in
  Psychology}.\hskip 1em plus 0.5em minus 0.4em\relax Elsevier, 1988, vol.~52,
  pp. 139--183.

\bibitem{cursor_ai}
{Anysphere}, ``{Cursor}: {AI}-powered code editor,'' \url{https://cursor.com/},
  Anysphere, 2023, {AI}-assisted integrated development environment.

\bibitem{friedman2022vendiscore}
D.~Friedman and A.~B. Dieng, ``{The Vendi Score}: A diversity evaluation metric
  for machine learning,'' 2022, arXiv:2210.02410.

\bibitem{zhang2025qwen3embedding}
Y.~Zhang, M.~Li, D.~Long \emph{et~al.}, ``{Qwen3 Embedding}: Advancing text
  embedding and reranking through foundation models,'' 2025, arXiv:2506.05176.

\bibitem{oquab2024dinov2learningrobustvisual}
M.~Oquab, T.~Darcet, T.~Moutakanni \emph{et~al.}, ``{DINOv2}: Learning robust
  visual features without supervision,'' 2024, arXiv:2304.07193.

\bibitem{sirigiri2026diversityactuallymeasurefast}
S.~Sirigiri, N.~S. de~Lara, C.~Agia, F.~Shkurti, and F.~Ramos, ``{Diversity You
  Can Actually Measure}: A fast, model-free diversity metric for robotics
  datasets,'' 2026, arXiv:2603.11634.

\bibitem{fang2026molmoact2}
H.~Fang, J.~Duan, D.~Clay \emph{et~al.}, ``{MolmoAct2}: Action reasoning models
  for real-world deployment,'' \emph{arXiv preprint arXiv:2605.02881}, 2026.

\bibitem{deshpande2026molmob0t}
A.~Deshpande, M.~Guru, R.~Hendrix \emph{et~al.}, ``{MolmoB0T}: Large-scale
  simulation enables zero-shot manipulation,'' \emph{arXiv preprint
  arXiv:2603.16861}, 2026.

\bibitem{intelligence2025pi05visionlanguageactionmodelopenworld}
{Physical Intelligence}, K.~Black, N.~Brown \emph{et~al.}, ``$\pi_{0.5}$: a
  vision-language-action model with open-world generalization,'' 2025,
  arXiv:2504.16054.

\bibitem{nvidia2025gr00tn1openfoundation}
{NVIDIA}, J.~Bjorck, F.~Casta{\~n}eda \emph{et~al.}, ``{GR00T N1}: An open
  foundation model for generalist humanoid robots,'' 2025, arXiv:2503.14734.

\bibitem{agarwal2026cosmos}
N.~Agarwal, A.~Ali, J.~Allen \emph{et~al.}, ``{Cosmos 3}: Omnimodal world
  models for physical {AI},'' \emph{arXiv preprint arXiv:2606.02800}, 2026.

\bibitem{zheng2026x}
J.~Zheng, J.~Li, Z.~Wang \emph{et~al.}, ``{X-VLA}: Soft-prompted transformer as
  scalable cross-embodiment vision-language-action model,'' in
  \emph{International Conference on Learning Representations}, vol. 2026, 2026,
  pp. 60\,580--60\,606.

\bibitem{sun2026vla}
J.~Sun, W.~Zhang, Z.~Qi \emph{et~al.}, ``{VLA-JEPA}: Enhancing
  vision-language-action model with latent world model,'' in \emph{European
  Conference on Computer Vision}.\hskip 1em plus 0.5em minus 0.4em\relax
  Springer, 2026, pp. 478--497.

\bibitem{yuan2026fast}
T.~Yuan, Z.~Dong, Y.~Liu, and H.~Zhao, ``{Fast-WAM}: Do world action models
  need test-time future imagination?'' \emph{arXiv preprint arXiv:2603.16666},
  2026.

\end{thebibliography}
}
%%%%%%%%%%%%%%%%%%%%%%%%%%%%%%%%%%%%%%%%%%%%%%%%%%%%%%%%%%%%%%%%%%%%%%%%%%%%%%%%

\end{document}